\documentclass{article}
\PassOptionsToPackage{numbers,compress}{natbib}
\usepackage[dblblindworkshop, final]{neurips_2026}
\usepackage[utf8]{inputenc}
\usepackage[T1]{fontenc}
\usepackage{amsmath,amssymb,amsfonts}
\usepackage{graphicx,booktabs,makecell,multirow}
\usepackage{microtype,xcolor,caption,url}
\usepackage{hyperref}
\usepackage{algorithm,algpseudocode}
\usepackage{todonotes}
\usepackage[nameinlink,noabbrev]{cleveref}
\hypersetup{hidelinks}
\title{Beyond Task Success in\\Language-Conditioned Robotics}
\workshoptitle{RoboPAD: Post-Training Adaptation of Robot Foundation Models}
\author{%
  \textbf{Margareta A. Kulcsar\textsuperscript{1,2,3}}\thanks{Equal contribution.} \quad
  \textbf{Ege Gursoy\textsuperscript{1}}\footnotemark[1] \quad
  \textbf{Raffaella Bernardi\textsuperscript{4}} \\
  \textbf{Alessandro Suglia\textsuperscript{5}} \quad
  \textbf{Stefania Bracci\textsuperscript{6}} \quad
  \textbf{Joao Cavalcanti Santos\textsuperscript{7}} \\
  \textbf{Vincent Bonnet\textsuperscript{1,3,8}} \quad
  \textbf{Ludovic Righetti\textsuperscript{1,2,3}} \quad
  \textbf{Nicolas Mansard\textsuperscript{1,3}} \\[0.5em]
  \textsuperscript{1}LAAS-CNRS\quad
  \textsuperscript{2}New York University \quad
  \textsuperscript{3}ANITI \\
  \textsuperscript{4}Freie Universit\"at Bozen \quad
  \textsuperscript{5}University of Edinburgh \quad
  \textsuperscript{6}University of Trento \\
  \textsuperscript{7}LIRMM, University of Montpellier \quad
  \textsuperscript{8}IPAL Singapore \quad
}

\begin{document}
\maketitle

\begin{abstract}
Natural language offers a way to connect human intentions with robot actions. Understanding this connection requires examining how instructions are represented and translated into behavior. We bring together two empirical studies that examine this process in learned policies and language-guided control.
The first investigates language grounding after finetuning vision-language-action models (VLAs) on a pick-up task using simulated and real-robot demonstrations. Instruction words can become shortcuts to recorded motions, including when the attribute they describe is irrelevant to the required movement. The training prompts also shape whether language or vision supplies these motion cues. These findings motivate studying data biases, designing losses that encourage joint use of both modalities, and using targeted input interventions to assess grounding.
The second study examines language-generated costs for a predictive robot controller. We compare pairs of costs generated for the same instruction that favor nearly the same motions in a shared set of examples. Replanning from the robot's current state appears to limit much of the resulting variation in motion. Selecting candidates by rank also produces more consistent task outcomes and better instruction adherence. Its effect on task completion depends on the availability of feasible motions, with gains when feasible motions are scarce and a possible trade-off between adherence and success in the confirmatory dense setting.
The findings from these studies underscore the impact of language instructions on robot behavior alongside task performance.

\end{abstract}

\section{Introduction}
\label{sec_intro}

Natural language can guide robot behavior through policies that predict actions directly or through generated objectives that a controller optimizes. In both cases, evaluating the connection between an instruction and the resulting behavior requires measurements of input dependence and instruction compliance alongside task success~\cite{vla_source,mpc_source}. These measurements help establish how a system translates language into motion and whether that motion satisfies the stated requirement.

Vision-language-action (VLA) models extend vision-language models to robotic control by generating actions from visual observations and natural language instructions~\cite{gr00tn1_2025,pi05}. These models aim to transfer the broad visual and semantic knowledge acquired during large-scale pretraining to action generation. Finetuning is often needed to adapt them to unseen environments, and its effects on the relationship between language, vision, and action remain poorly understood. In particular, correlations in the demonstrations may encourage models to associate instruction words with memorized motions~\cite{vla_source}. A policy can complete a task using these associations, so understanding its behavior requires examining which inputs guide its actions.

Language can also specify behavior through objective functions generated by large language models (LLMs) and evaluated by a sampling-based model predictive controller (MPC)~\cite{yu2023l2r,ma2024eureka,xie2024text2reward}. This approach separates the specification of a desired behavior from the computation of the controls needed to realize it. The resulting behavior depends on both the preferences expressed by the objective and their numerical encoding. Two generated costs can agree on which motions are preferable and still produce different control updates because the controller responds to the magnitude of the cost differences~\cite{mpc_source}.

The effect of this numerical sensitivity on executed behavior depends on closed-loop control. Subsequent replanning may attenuate a difference in a single update, leaving little observable change in the trajectory. Using only the ordering of candidate motions removes sensitivity to their cost magnitudes, although those magnitudes may contain information useful for task completion. Evaluating generated objectives therefore requires measuring trajectory variation, task performance, and instruction compliance together.

This paper brings together two empirical investigations of these questions. The first uses controlled input interventions to examine language grounding after VLA finetuning. The second uses paired closed-loop executions to examine cost-representation robustness in language-guided MPC. Each study is interpreted within its own task and architecture. Together, they show how measurements of input dependence and robustness complement task performance when assessing the relationship between instructions and behavior.
\section{Language Grounding after VLA Finetuning}
\label{sec_vla}

\subsection{Experimental setup and interventions}

The first study examines reaching and grasping with a single object on a table. The objects vary across three shapes (cube, capsule, or ball), two colors (blue or red), and two sizes (large or small), yielding twelve configurations. We collect successful human-teleoperated demonstrations in simulation using robosuite~\cite{robosuite2020} with a Fourier GR1 robot model and on a real Unitree G1 robot using the XR-Teleoperate framework~\cite{xr-teleoperate}. Each demonstration is annotated with either a specific prompt (e.g. ``Pick up the small red ball'') or a generic prompt (e.g. ``Pick up the object''). We evaluate GR00T-N1.6 and $\pi_{0.5}$ before and after finetuning.

Each object is recorded in a separate teleoperation session, with a break between objects. As a result, demonstrations for the same object share a session-specific motion style, and its attribute words, including color, become predictive of the arm behavior. To examine the effect of this association, we construct a color twin dataset by copying the exact motions recorded for red objects, recoloring the objects blue, and updating the corresponding prompts. Red and blue objects then share identical recorded motions, removing color as a predictor of motion.

We examine the resulting models through offline and closed-loop evaluation. In the \textit{offline inference} setting, we provide observations from the training dataset and collect predicted actions, attention scores, and hidden states. These in-distribution observations allow us to examine what the models learned from the demonstrations. In the \textit{closed-loop inference} setting, we execute the actions of simulation-trained models sequentially in the simulation environment, producing rollouts that can differ from the demonstrations. The real-robot data is used for training and offline analysis, and closed-loop evaluation is confined to simulation.

To quantify the effect of an input intervention, we define \emph{pull} as the extent to which the predicted action shifts toward the indicated object's typical motion at the same task phase. A pull of 0 indicates no shift, 1 a full shift toward the target motion, and negative values a shift away. We use this measure to assess the effects of synonym replacements and mismatched prompt--image pairs. For the color twin dataset, the identical red and blue motions require a different readout. We compare the action change with the prediction error and the noise floor from repeated identical inputs. We also assess whether the model follows the color specified in the prompt after converting the input image to brightness-corrected grayscale, which removes visual color information.

To relate these behavioral responses to internal representations, we use linear regression probes to decode attributes from hidden states with and without interventions. We also examine image attention scores to assess whether a VLA visually tracks an object moved to an out-of-distribution position and whether this tracking relates to its actions.

\subsection{Instruction words and demonstration shortcuts}
We first replace shape and color attributes in the prompt with other values from the training dataset while holding the image fixed. The positive pull values in Table~\ref{tab_color_pull} show that predicted actions shift toward the motion associated with the new word. This pattern appears in both GR00T and $\pi_{0.5}$ across the simulation and real datasets. When the color-motion association is removed in the color twin dataset, the action change induced by a color-word swap drops to the noise level for GR00T and close to it for $\pi_{0.5}$. These observations show that a color word can serve as a shortcut to a recorded motion when the training data associate the two, even when color is semantically irrelevant to the required movement.

\begin{table}[h]
    \centering
    \small
    \caption{Pull toward the motion associated with the substituted color or shape word during reaching and grasping.}
    \label{tab_color_pull}
    \begin{tabular}{lcc}
        \toprule
        Model & \makecell{Color word\\Reach / Grasp} & \makecell{Shape word\\Reach / Grasp} \\
        \midrule
        GR00T sim original & $+0.18/+0.15$ & $+0.17/+0.12$ \\
        $\pi_{0.5}$ sim original & $+0.33/+0.21$ & $+0.29/+0.20$ \\
        \midrule
        GR00T real & $+0.35/+0.34$ & $+0.34/+0.37$ \\
        $\pi_{0.5}$ real & $+0.29/+0.29$ & $+0.31/+0.38$ \\
        \midrule
        GR00T color twin & -- & $+0.19/+0.16$ \\
        $\pi_{0.5}$ color twin & -- & $+0.29/+0.27$ \\
        \bottomrule
    \end{tabular}
\end{table}

In this comparison, we demonstrate that color words act as cues for movements learned from demonstrations, since the response largely disappears when red and blue objects share the same recorded movements.

\subsection{Language-vision dependence versus task success}

The prompt interventions show that instruction words can carry motion associations. To determine how the same associations enter through vision, we compare the pull induced by changing the color word with the pull induced by recoloring the object in the image, while holding the other input fixed.

\begin{figure}[h]
    \centering
    \includegraphics[width=0.6\linewidth]{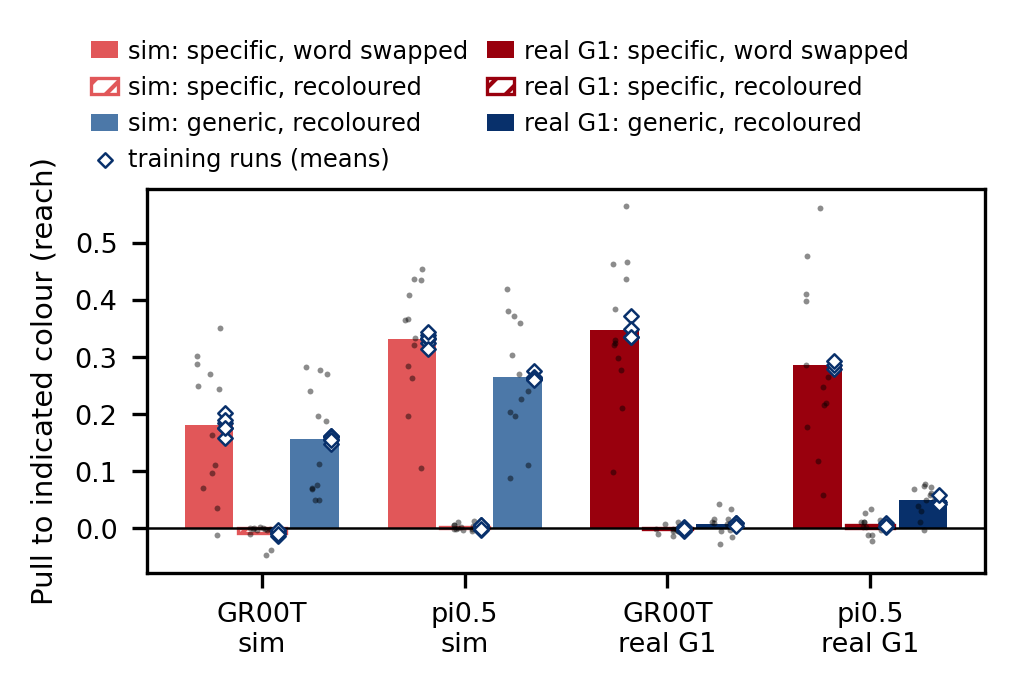}
    \caption{Pull toward the typical motion associated with the new color. Models trained with specific prompts respond more strongly to a changed color word, while models trained with generic prompts respond to image recoloring.}
    \label{fig_vla_inputs}
\end{figure}

Figure~\ref{fig_vla_inputs} shows that models trained with specific prompts respond strongly to the color word (pull 0.18-0.35) and minimally to a recolored object (pull $\approx 0$), across both simulation and real data. For models trained with generic prompts, color is available only through the image. These models respond to image recoloring in simulation and, more weakly, on real data. Thus, removing descriptive words from the prompt can transfer the learned motion association from language to vision, preserving the shortcut through a different modality.

\begin{figure}[h]
    \centering
    \includegraphics[width=0.6\linewidth]{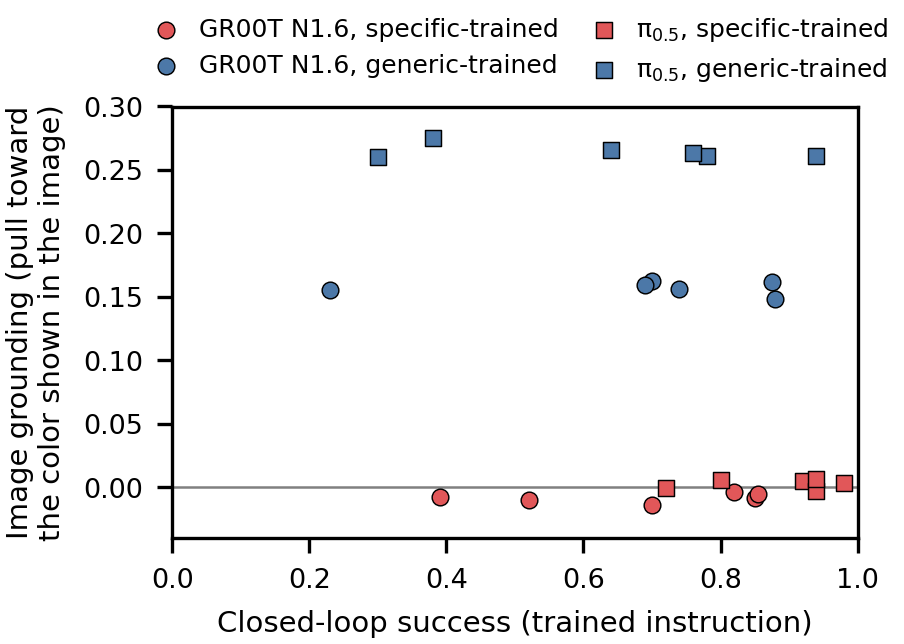}
    \caption{Closed-loop success and offline image-color dependence for each finetuned model. Success is evaluated with the trained instructions using the small red cube and large red ball for GR00T and the large red cube for $\pi_{0.5}$. Image-color dependence is measured as pull toward the motion associated with the image color on training observations.}
    \label{fig_vla_success}
\end{figure}

We next relate these differences in input dependence to closed-loop task success using simulation-trained models and the instruction type for the objects listed in Figure~\ref{fig_vla_success}. GR00T policies trained with specific and generic prompts both achieve an average success rate of 0.69. Their dependence on image color largely differs, with an average pull of $-0.01$ for specific prompts and 0.16 for generic prompts. For $\pi_{0.5}$, policies with little image-color dependence achieve an average success rate of 0.88 and an average pull of 0.00, compared with success rate 0.63 and pull 0.27 for the more image-color-dependent generic policies. These comparisons show how similar or higher task success can coexist with weaker sensitivity to visual color, motivating direct measurements of the inputs that guide the policy.

We show that the same color cue can enter through words or images, and similar grasp success can conceal differences in how the models use these inputs and how learned associations between inputs and actions shape a policy's response to instructions. 

In language-guided predictive controllers, this connection passes through an explicit cost function. We next examine how the numerical representation of that function affects the controller when generated costs express similar motion preferences.

\section{Cost-Representation Robustness in Language-Guided MPC}
\label{sec_mpc}
\subsection{Experimental setup and cost programs}

\begin{figure}[h]
    \centering
    \includegraphics[width=\linewidth]{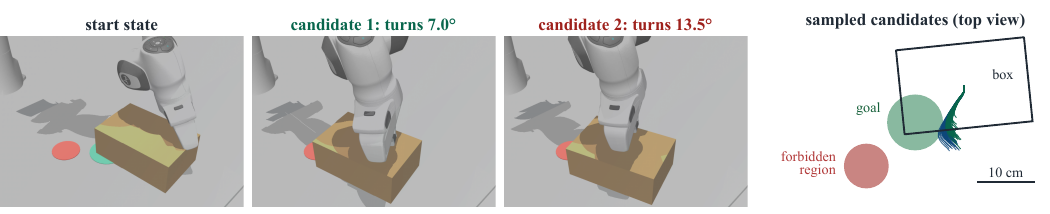}
    \caption{Simulated pushing task and sampled box paths. The arm pushes the box toward the goal (green) while avoiding the forbidden region (red). In the top view, green paths avoid the region and blue paths enter it.}
    \label{fig_mpc_task}
\end{figure}

The second study examines how different cost programs generated for the same instruction affect robot behavior and whether using only the ranking of possible motions helps it follow the instruction~\cite{mpc_source}. We use a simulated Franka arm to push a box toward a goal while avoiding a circular forbidden region (Figure~\ref{fig_mpc_task}). For each instruction, a language model generates a Python function that assigns a cost to a predicted motion. We call this function a \emph{cost program}, with lower values indicating preferred motions. The twelve requirements cover box clearance, rotation, speed, gripper contact face, and their combinations.

At each planning step, the controller simulates 128 candidate motions around a control sequence supplied by a fixed learned policy. Adaptive weighting uses cost differences to give better candidates more influence, while adjusting how many candidates contribute substantially~\cite{watson2023essps}. The \emph{rank} rule gives equal weight to a selected fraction of the lowest-cost candidates~\cite{rubinstein2004cem,ollivier2017igo}. The controller combines the candidates using one of these rules, executes 80\,ms of control, and plans again from the observed state. Each episode lasts 1.2\,s.

We reposition the forbidden region to create \emph{dense} settings, where 50-70\% of sampled motions are feasible, and \emph{sparse} settings, where 4-8\% are feasible. These settings test the controller when many or few motions can move the box while avoiding the region.

We select 60 pairs of programs produced by a proprietary model and an open-weight 7B model (Qwen2.5-Coder-7B-Instruct \citep{qwen2, hui2024qwen2}), requiring nearly identical rankings on a shared set of 1,024 predicted motions. Each pair is evaluated from the same 30 initial conditions using matched random samples. We then test 120 newly selected program pairs from 30 new starting positions to check whether the improvements in consistency and instruction following also appear in these new cases. We keep the controller settings fixed.

We measure path separation as the root-mean-square horizontal distance between the two box positions over time. A success is defined by reaching within 5\,cm of the goal without entering the forbidden region. Compliance is checked against limits fixed for each instruction before evaluation. Outcome disagreement is the fraction of paired runs in which only one program succeeds. We report paired differences as rank minus adaptive weighting, with 95\% uncertainty intervals accounting for shared program pairs, initial conditions, and instruction groups.

\subsection{Cost representation and executed motion}

\begin{figure}[h]
    \centering
    \includegraphics[width=0.6\linewidth]{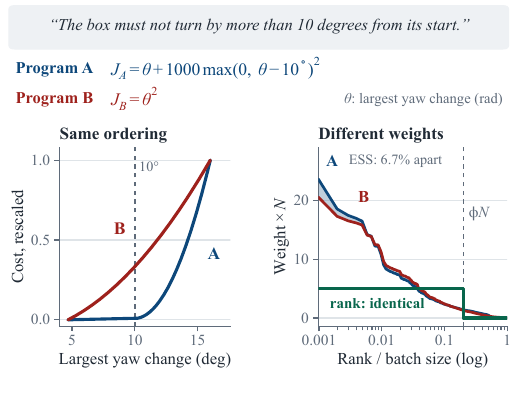}
    \caption{Two generated costs for a ten-degree rotation limit. The programs order the reference motions identically and assign different cost gaps. Their different treatment of angle differences allows rankings to diverge on other motions.}
    \label{fig_mpc_mechanism}
\end{figure}

We first compare how the rules respond to costs that express similar motion preferences. For the instruction to keep box rotation within ten degrees of its starting orientation, Figure~\ref{fig_mpc_mechanism} shows a program with a strong penalty beyond the limit and another that squares rotation throughout. These programs rank the reference motions identically while assigning different gaps between costs.

Adaptive weighting can respond to these gaps with different control updates. For the same candidates, rank gives the same update whenever their ordering, tie handling, and selected count stay fixed. Agreement on the reference motions can break down on new motions encountered during execution, so paired programs can still produce different paths under rank.

\begin{figure}[h]
    \centering
    \includegraphics[width=0.6\linewidth,trim=252bp 0bp 0bp 0bp,clip]{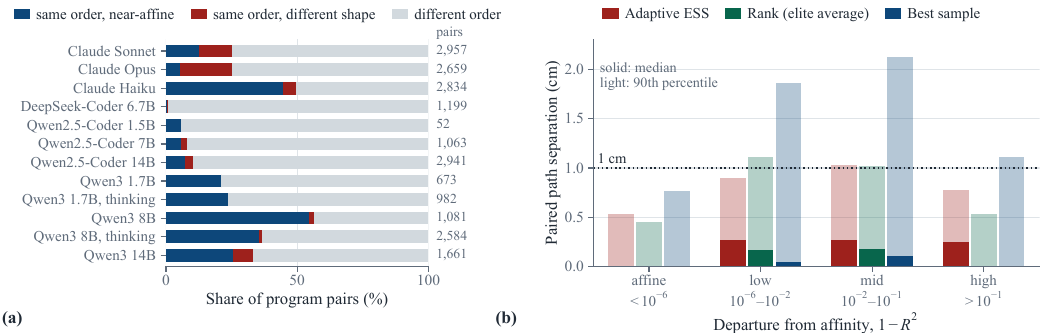}
    \caption{Paired box-path separation in the first evaluation's dense setting. Groups range from simple changes of cost scale and offset (affine) to larger changes in shape. Solid bars show medians and light bars the 90th percentile. Best sample selects the single lowest-cost candidate.}
    \label{fig_mpc_paths}
\end{figure}

In the first evaluation's dense setting, the median separation between paired box paths is 2.0\,mm with adaptive weighting and 0.1\,mm with rank (Figure~\ref{fig_mpc_paths}). The difference in mean separation is $-0.6$\,mm, with a 95\% interval of $[-1.3,+0.2]$\,mm. Separations above 1\,cm occur in 7.2\% and 7.5\% of paired runs, respectively. Larger separations mainly occur when programs disagree about candidate ordering during execution.

The results show that the costs that express similar preferences produce closely matching box paths in most tested cases. Although their numerical differences can change the action chosen at an individual planning step, these changes usually remain small in the executed motion. The controller repeatedly observes the box and adjusts its next action, providing opportunities to correct earlier differences, which helps explain why sensitivity to cost values at a single planning step can coexist with similar overall paths.

\subsection{Instruction compliance versus task success}

\begin{figure}[h]
    \centering
    \includegraphics[width=\linewidth]{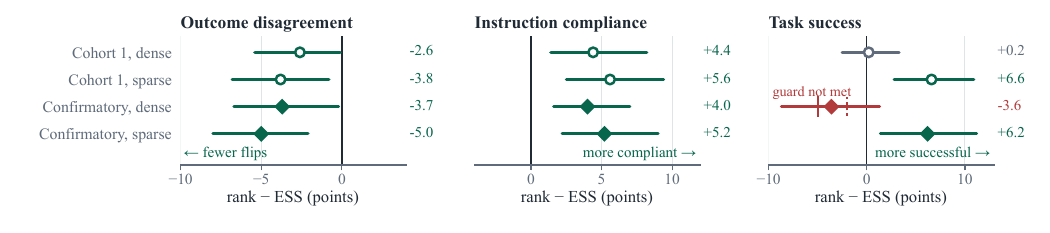}
    \caption{Rank minus adaptive weighting in percentage points. Circles show the first evaluation and diamonds the follow-up, each in dense and sparse settings. Bars show the reported 95\% intervals.}
    \label{fig_mpc_effects}
\end{figure}

We next examine whether these rules change the outcomes of the executed motions. Rank reduces outcome disagreement and increases instruction compliance in both settings and both evaluation sets (Figure~\ref{fig_mpc_effects}). Paired programs therefore more often agree on success or failure, and executed motions more often meet the instruction. Since agreement can include two failures, we also check task success.

In the first evaluation, the success difference between rank and adaptive weighting is $+0.2$ percentage points in the dense setting and $+6.6$ in the sparse setting. In the second evaluation, the success difference between rank and adaptive weighting is $-3.6$ percentage points in the dense setting and $+6.2$ in the sparse setting

In the second evaluation’s dense setting, rank’s success rate drops by more than the two percentage points we agreed to accept before testing. The uncertainty interval also extends below our limit of a $-5$ points. Rank improves success when feasible motions are scarce, while the dense result leaves a substantial loss possible. We therefore cannot conclude that rank improves consistency and instruction following while maintaining task success.



Costs that express similar preferences produce closely matching box paths under both rules, showing that differences in cost representation have a small effect on overall motion in this task. Instruction following, however, depends on how the sampled motions are combined. Rank averages only the best 20\% of motions, while adaptive weighting gives more motions substantial influence. 

Under both methods, instruction following becomes worse as more motions contribute. Focusing on fewer motions therefore provides a concrete explanation for the rank advantage. Rank’s combined strategy of using motion rankings and focusing on fewer candidates delivers better instruction following in these experiments.

\section{Implications for Evaluating Language-Conditioned Robots}
\label{sec_implications}

For finetuned VLAs, successful grasping can rely on associations between descriptive words and recorded movement styles. Comparing responses to changes in language and vision makes these associations visible, while the color twin comparison connects them to the design of the demonstrations. Such tests may help explain how training data shape a policy's use of instructions.

For language-guided MPC, the choice of weighting rule affects how reliably the robot follows the requested behavior. Rank improves instruction following across the tested settings and increases task success when feasible motions are scarce. Its success advantage depends on the setting, with the dense evaluation leaving a loss possible.

In applications where language guides robot actions, examining the cues behind a movement and the requirements met during execution may help explain what supports successful behavior. Measuring task completion together with agreement across generated costs also distinguishes consistent success from repeated failure.

\section{Limitations and Conclusion}

The VLA experiments examine two models grasping a single object. Closed-loop tests use simulation and selected objects with their training instructions. Extending these tests to multiple objects, new requests, and physical robots would help assess how broadly the observed language use carries over.

The MPC experiments use one simulated task, one fixed policy, two model families, and short episodes. The strongest differences in cost shape occur mainly for rotation limits. Rank combines motion rankings with a narrower selection of candidates, so the findings apply to this combined strategy. Instruction compliance is measured against limits chosen by the authors, and the second evaluation shares 68 of its 132 programs with the first. Longer runs with new programs, other tasks, and physical robots would test whether the observed benefits persist.

Both studies demonstrate practical ways to examine how instructions influence robot behavior. Input changes expose learned motion associations, while paired executions reveal how generated costs and controller choices affect instruction following and task completion.

This work contributes practical interpretations for understanding how language guides robot behavior, from associations learned during finetuning to the use of generated costs in control. These findings help the field develop and evaluate systems that follow instructions more reliably across changing conditions.

\section*{Acknowledgments}
This work was supported in part by the US National Science Foundation under Grants 2222815 and 2315396, by gifts from Wandercraft, Ultra, NVIDIA, Infinite Machines and in part by the French AI Interdisciplinary Institute ANITI. ANITI is funded by the France 2030 program under Grant Agreement number ANR-23-IACL-0002. Furthermore, this work was granted access to the HPC of recources of IDRIS under the allocations AD011017069, AD011017069R1, AD011017185 and A0201017555 made by GENCI.
\
\bibliographystyle{unsrtnat_short}
\bibliography{references}
\end{document}